%% file: EVFGen.tex
\documentclass[letterpaper,journal]{IEEEtran}
\usepackage{amsmath,amsfonts,dsfont}
\usepackage{graphicx}
\usepackage{booktabs}
\usepackage{cite}
\usepackage[hyphens]{url}
\newcommand{\affmark}[1]{\raisebox{0.62ex}{\scriptsize #1}}

\begin{document}
\title{EVFGen: Enhancing E-commerce Visual Effects in Video Generation via Reinforcement Learning}
\author{Run~Ling\affmark{1,4,*}, Jing~Wang\affmark{2}, Jian~Lu\affmark{3}, Ao~Ma\affmark{1,{\dag},{\ddag}},
Ke~Cao\affmark{1,*}, Wei~Feng\affmark{1}, Zhanjie~Zhang\affmark{1}, Hao~Wang\affmark{1},\\
Jinghe~Hu\affmark{1}, and Guibing~Guo\affmark{4,{\dag}}\\[7pt]
\normalfont\normalsize
\affmark{1}\hspace{0.28em}JD.com, Beijing, China\\
\affmark{2}\hspace{0.28em}Sun Yat-sen University, Shenzhen, China\\
\affmark{3}\hspace{0.28em}Chongqing University of Posts and Telecommunications, Chongqing, China\\
\affmark{4}\hspace{0.28em}Software College, Northeastern University, Shenyang, China\\[4pt]
E-mail: runling001@hotmail.com, maaoaoma@126.com, guogb@swc.neu.edu.cn%
\thanks{\affmark{*}\hspace{0.35em}These authors contributed equally to this work.}%
\thanks{\affmark{\dag}\hspace{0.35em}These authors are the corresponding authors.}%
\thanks{\affmark{\ddag}\hspace{0.35em}Project leader.}}

\makeatletter
\def\ps@evfpreprint{%
  \let\@oddhead\@empty \let\@evenhead\@empty
  \def\@oddfoot{\hfil\thepage\hfil}\def\@evenfoot{\hfil\thepage\hfil}}
\makeatother
\pagestyle{evfpreprint}
\maketitle
\thispagestyle{evfpreprint}

\begin{abstract}
Recent advances in video generation have achieved remarkable visual fidelity in open-domain scenarios. However, e-commerce visual effects (EVF) videos introduce commercial constraints beyond visual realism, requiring persistent product identity, stable text rendering, and coherent yet persuasive motion design. These constraints reveal a mismatch between reconstruction-based training objectives and the multi-dimensional requirements of EVF videos, which cannot be fully addressed by supervised fine-tuning alone.
We present EVFGen, a reinforcement learning framework for enhancing e-commerce visual effects in video generation. The key idea is to model commercial video quality through a set of human-aligned reward components. Specifically, we introduce three complementary rewards: \textit{Identity Consistency Score} to quantify temporal product fidelity, \textit{Visual Text Score} to measure text accuracy and stability, and \textit{Creativity Coherence Score} to evaluate visual narrative evolution under commercial constraints. These reward components jointly characterize the core dimensions of EVF and provide direct optimization signals without training an additional reward model. We integrate them into a Group Relative Policy Optimization (GRPO) framework, enabling stable and scalable policy updates for diffusion-based video models.
Extensive experiments show that EVFGen improves product consistency, text stability, and creative coherence while preserving general visual quality. Human studies further validate the alignment between the proposed rewards and user preferences, demonstrating the effectiveness of reward-driven optimization for real-world e-commerce video generation.
\end{abstract}

\begin{IEEEkeywords}
E-commerce, video generation, diffusion models, reinforcement learning.
\end{IEEEkeywords}

\section{Introduction}
\label{sec:intro}

\begin{figure*}[htbp]
    \centering
    \includegraphics[trim=6bp 0bp 5bp 0bp,clip,width=\textwidth]{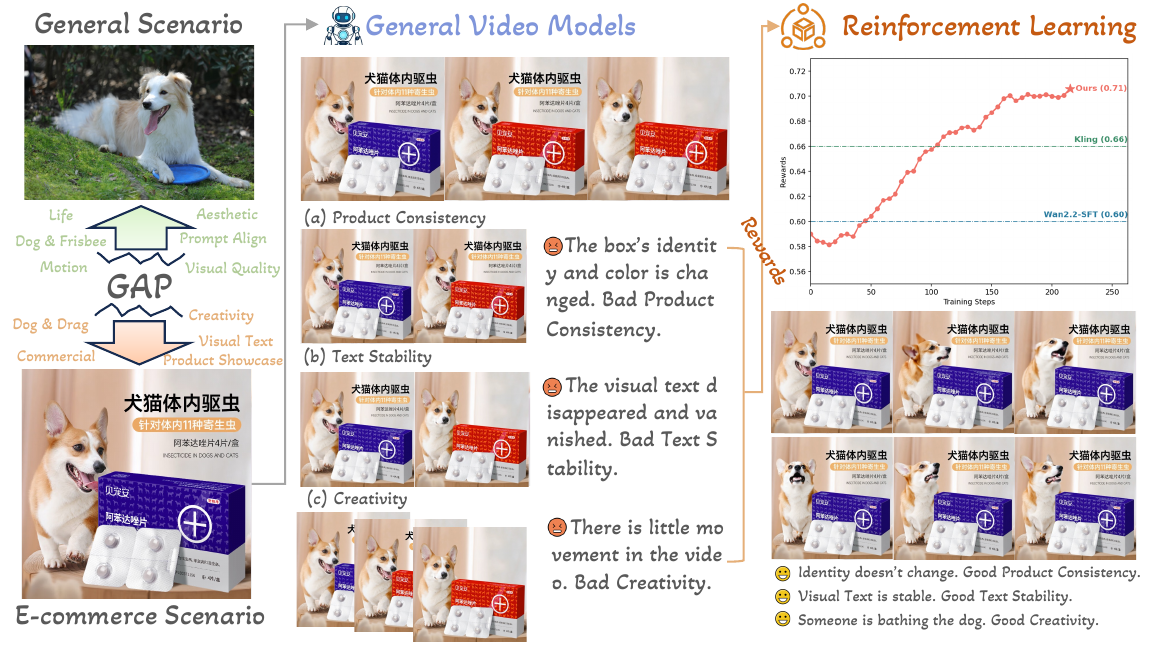}
    \caption{Comparison between general scenario and E-commerce scenario, illustrating the gap in product consistency, text stability, and creativity, and showing how EVFGen improves reward performance during training.}
\label{fig:fig1}
\end{figure*}

\IEEEPARstart{R}{ecent} advances in video generation have enabled remarkable progress in open-domain content creation. With diffusion transformers and large-scale pretraining, models such as Wan~\cite{wan21}, Kling~\cite{keling}, and Seedance~\cite{jimeng} can synthesize visually realistic and temporally coherent videos from textual or visual inputs. These developments have significantly expanded generative applications, including entertainment, filmmaking, and social media production.

Despite these successes, generating high-quality \textit{e-commerce visual effects} (EVF) videos remains challenging, as shown in Fig.~\ref{fig:fig1}. Commercial product videos are governed by stricter structural constraints than general open-domain content. Beyond visual realism, they require persistent product identity across frames, stable and accurate rendering of textual elements, and creative yet semantically coherent motion that reinforces commercial intent. These requirements reveal a gap between conventional video generation objectives and the demands of real-world commercial production.

A straightforward adaptation strategy is supervised fine-tuning (SFT) on domain-specific data. However, SFT encounters two inherent limitations. First, high-quality commercial videos are relatively scarce, limiting the availability of strong and diverse supervision signals. Second, reconstruction-based objectives primarily optimize perceptual similarity and do not explicitly enforce higher-level semantic constraints such as temporal identity persistence, textual stability, or structured creative evolution. Consequently, fine-tuned models may suffer from product distortion, unstable text rendering, or visually incoherent motion patterns.
Reinforcement learning (RL) provides a natural framework for directly optimizing human-centered and multi-dimensional objectives that are difficult to encode through reconstruction losses. In particular, Group Relative Policy Optimization (GRPO)~\cite{shao2024deepseekmath} enables stable policy updates without explicit value estimation, reducing training instability in large generative models. Its group-wise advantage normalization further facilitates scalable optimization for diffusion and flow-matching (FM) video architectures~\cite{flow-matching,re-flow}.

However, existing GRPO-based approaches~\cite{xue2025dancegrpo,liu2505flow} primarily target compositional reasoning or motion-related quality improvements, and do not provide reward formulations that explicitly capture the structured commercial constraints required in EVF videos.

To bridge this gap, we propose \textbf{EVFGen}, a reinforcement learning framework to enhance EVF in video generation. The key idea is to decompose commercial video quality into three human-aligned and computationally measurable reward components:
(1) \textit{Identity Consistency Score (ICScore)} for temporal product fidelity,
(2) \textit{Visual Text Score (VTScore)} for text accuracy and stability, and
(3) \textit{Creativity Coherence Score (CCScore)} for structured and commercially meaningful visual evolution.
These rewards capture complementary dimensions of commercial video quality and are integrated into a GRPO optimization pipeline to guide policy learning.

Extensive experiments demonstrate that EVFGen significantly improves product consistency, text stability, and creative coherence while preserving overall visual quality. Human studies further confirm strong alignment between the proposed reward metrics and user preference. Our results highlight the effectiveness of reward-driven optimization for bridging the gap between general video generation and structured commercial video production.
Our main contributions are summarized as follows:
\begin{itemize}
    \item We formulate e-commerce visual effects generation as a structured multi-objective alignment problem under temporal identity, textual stability, and creative coherence constraints.
    \item We design three human-aligned reward functions that decompose commercial video quality into measurable and optimizable components.
    \item We integrate these rewards into a GRPO-based reinforcement learning framework, enabling stable policy optimization for diffusion-based video models.
    \item We demonstrate through quantitative evaluation and human studies that reward-driven optimization substantially improves commercial video quality.
\end{itemize}

\section{Related Work}

\textbf{Video Generation and Evaluation.}
Recent video generation has advanced rapidly with latent diffusion and transformer-based architectures, including DiT~\cite{dit}, CogVideoX~\cite{cogvideox}, HunyuanVideo~\cite{hunyuanvideo}, and Wan~\cite{wan21}, which improve temporal coherence over earlier GAN~\cite{gan,stylegan}- or VAE-based~\cite{wfvae} pipelines. Recent systems further exploit inter-frame motion consistency for efficient generation~\cite{tcsvt_denoisingreuse} and support training-free transition synthesis~\cite{tcsvt_tvg}. Generators also increasingly condition on a reference input: subject-conditioned video models keep the referenced subject consistent across frames through scale-aware modulation and Fourier-domain fusion~\cite{ling2026mofu} or through test-time training of the motion and appearance prior~\cite{bi2025customttt}, while cross-frame textual guidance~\cite{feng2025fancyvideo} strengthens temporal consistency for free-form motion, and rendered text has itself become an explicit target of generation and editing~\cite{liu2026innotext}. Such controls are typically validated on general data with aggregate fidelity or aesthetic scores rather than on product-level identity and label readability, which are the quantities commercial EVF videos depend on. Existing metrics and benchmarks, such as FID~\cite{fid}, IS~\cite{IS}, FVD~\cite{fvd}, VBench~\cite{Vbench,vbench++}, EvalCrafter~\cite{evalcrafter}, and MoGenVD~\cite{tcsvt_mogenvd}, evaluate generic realism, aesthetics, motion, or text--video alignment, but do not explicitly measure the structured e-commerce constraints of product identity, text stability, and coherent commercial creativity. General video quality assessment models~\cite{tcsvt_ugcvqa,tcsvt_lmvq} and consistency-preserving video editing~\cite{tcsvt_stablev2v} provide complementary perceptual and geometric signals, yet they are not designed to judge product-level fidelity or label readability.

\textbf{Reinforcement Learning for Diffusion Models.}
RL has been widely used to align generative models with human-centered objectives~\cite{prabhudesai2023aligning,clark2023directly,xu2023imagereward,peng1910advantage} and has recently been extended to diffusion-based generation~\cite{prabhudesai2024video,liang2024step,black2023training,miao2024training,yang2024using}. PPO-style methods~\cite{schulman2017proximal} require value estimation, DPO-based methods~\cite{rafailov2023direct,liu2025videodpo,wallace2024diffusion,yuan2024self} rely on preference data, and GRPO~\cite{shao2024deepseekmath} improves stability through group-wise advantage normalization, with recent applications to flow-matching models~\cite{liu2505flow,xue2025dancegrpo}. Unlike prior work that optimizes isolated objectives such as aesthetics or motion, EVFGen jointly optimizes product consistency, text stability, and creative coherence for commercial video generation.

\begin{figure*}[!t]
    \centering
    \includegraphics[trim=12bp 0bp 11bp 0bp,clip,width=\textwidth]{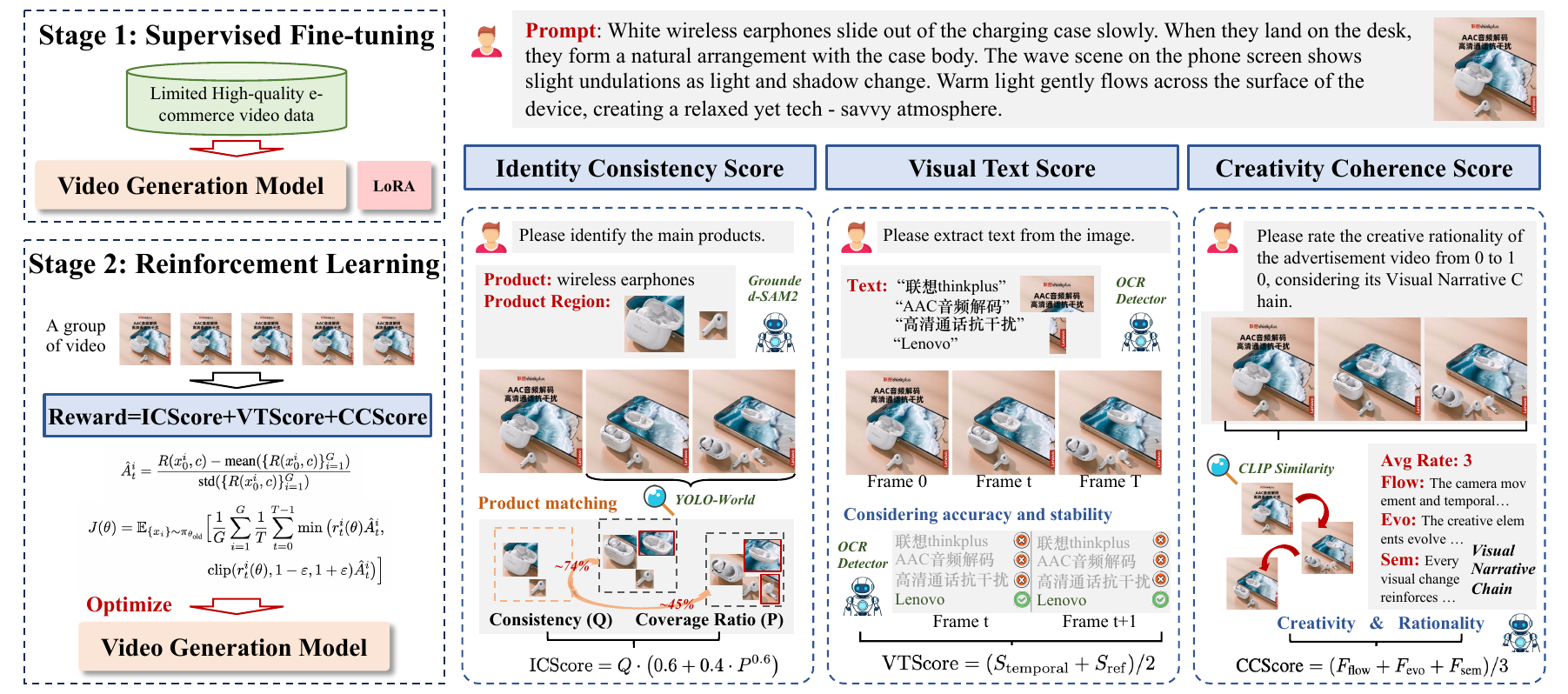}
    \caption{ Overall framework of EVFGen with SFT (Stage I) and RL (Stage II).}
\label{fig:main}
\end{figure*}

\section{Method}

\subsection{Preliminary}

In FM models~\cite{flow-matching}, we sample $x_0$ from the real data distribution $p_{\text{data}}(x_0)$ and $x_1$ from a standard Gaussian noise distribution $p_{\text{noise}}(x_1) = \mathcal{N}(0,I)$.
FM defines the noised data $x_t$ as a linear interpolation between $x_0$ and $x_1$:
\begin{equation}
x_t = (1 - t)x_0 + t x_1, \quad t \in [0,1].
\label{eq:fm_xt}
\end{equation}
The model learns a velocity field $v_\theta(x_t, t)$ by minimizing the FM objective.
Following Flow-GRPO~\cite{liu2505flow}, the denoising process of the flow model can be formulated as a Markov Decision Process (MDP)($\mathcal{S}$, $\mathcal{A}$, $\rho_0$, $P$, $R$):
\begin{equation}
\begin{split}
s_t = (c, t, x_t), \quad a_t = x_{t-1}, \\
\pi_\theta(a_t | s_t) = p_\theta(x_{t-1} | x_t, c),
\end{split}
\end{equation}
where $s_t$ denotes the state at step $t$, $c$ the conditioning inputs, $a_t$ the action, and $\pi_\theta$ the policy.
The transition is deterministic, $P(s_{t+1} | s_t, a_t) = (\delta_c, \delta_{t-1}, \delta_{x_{t-1}})$, where $\delta_y$ is the Dirac delta distribution centered at $y$, and the initial state distribution is $\rho_0(s_0)$. The reward is only provided at the final step:
\begin{equation}
R(s_t, a_t) =
\begin{cases}
r(x_0, c), & \text{if } t = 0, \\
0, & \text{otherwise}.
\end{cases}
\label{eq:reward}
\end{equation}
This formulation allows us to view the generative process as a policy $\pi_\theta$ that aims to maximize expected cumulative reward, bridging FM and RL.
Based on the MDP formulation, we can optimize the model via online RL. In EVFGen, given the input conditions $c$, which consists of the prompt $c_p$ and the reference image $c_r$, we samples a group of $G$ individual videos $\{x^i_0\}_{i=1}^G$ with the reverse SDE formulation following previous works~\cite{liu2505flow,xue2025dancegrpo}:
\begin{equation}
\begin{split}
\text{d} x_t = \Big[v_\theta(x_t, c, t) +\frac{\sigma_t^2}{2t}(x_t + \\
(1-t)v_\theta(x_t, c, t))\Big] \text{d}t + \sigma_t \, \text{d}w,
\end{split}
\label{eq:sde_sampling}
\end{equation}
where $\text{d}w$ denotes the Wiener process increments and $\sigma_t$ control the level of stochasticity during generation. This SDE preserves the same marginal distribution as the original deterministic ODE while enabling stochastic sampling required by RL. With the sampling method, we get the corresponding reverse-time trajectories $\{(x^i_T, x^i_{T-1}, \cdots, x^i_0)\}^G_{i=1}$. Then calculate the advantage of the $i$-th video by normalizing the group level rewards:
\begin{equation}
    \hat A^i_t = \frac{R(x_0^i, c) - \text{mean}(\{R(x_0^i, c)\}^G_{i=1})}{\text{std}(\{R(x_0^i, c)\}^G_{i=1})}
\end{equation}

Finally, the GRPO objective can be written as:
\begin{equation}
\begin{split}
J(\theta) =
\mathbb{E}_{\{x_i\} \sim \pi_{\theta_{\text{old}}}}
\Big[
\frac{1}{G}\sum_{i=1}^{G}
\frac{1}{T}\sum_{t=0}^{T-1}
\min
\big(
r_t^i(\theta)\hat{A}_t^i, \\
\operatorname{clip}(r_t^i(\theta), 1-\varepsilon, 1+\varepsilon)\hat{A}_t^i
\big)
\Big],
\end{split}
\label{eq:grpo_objective}
\end{equation}
where $r_t^i(\theta) = \frac{p_\theta(x_{t-1}^i|x_t^i, c)}{p_{\theta_{\text{old}}}(x_{t-1}^i|x_t^i, c)}$. This objective updates the policy model to favor generations with higher rewards while maintaining stability through clipping.

\begin{figure}[!tbp]
\centering
\includegraphics[trim=6bp 0bp 9bp 0bp,clip,width=\columnwidth]{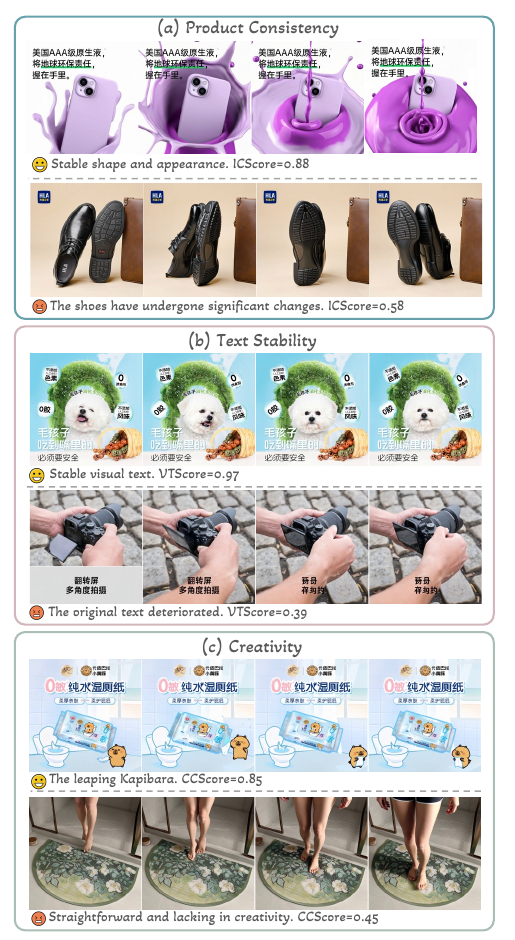}
\caption{Examples of videos receiving high and low scores under each EVF metrics.}
\label{fig:rewards}
\end{figure}

\subsection{EVF Reward Design} \label{subsec:rewards}

As shown in Fig.~\ref{fig:main}, EVFGen adopts a two-stage framework for I2V diffusion models: SFT first learns domain-specific EVF priors from curated data, and RL then directly optimizes structured commercial objectives. Unlike prior GRPO-based methods~\cite{liu2505flow,identity-grpo} that use separately trained reward models, we employ structured, human-aligned evaluation metrics as direct rewards, which correlate well with human preference. Specifically, we decompose EVF quality into three interpretable dimensions: product identity consistency, textual stability, and creative coherence, with corresponding rewards illustrated in Fig.~\ref{fig:rewards}.

\textbf{ICScore.}
Identity Consistency Score (ICScore) evaluates how faithfully and consistently the target product is preserved throughout a generated video.

We first localize the product region in the reference image using its category label with Grounded-SAM2~\cite{groundingdino,sam2}, isolating the product from background and textual elements. The extracted product region is denoted as $a_p$. This region serves as an image prompt and is fed into YOLO-World~\cite{yoloworld} for frame-level matching.
For each video, we uniformly sample $N$ frames and perform image-prompt detection using $a_p$ as the query. At frame $i$, YOLO-World produces a set of candidate regions $\{a_{s,k}^i\}_{k=1}^{K}$ with confidence scores $\{c_{s,k}^i\}_{k=1}^{K}$. To ensure reliable localization, detections below a predefined confidence threshold are discarded. The remaining regions are merged into a composite mask $a_s^i$, representing plausible product occurrences in frame $i$. The frame-level confidence $\tilde{c}_i$ is computed as the average confidence of the retained detections.

We embed both the reference product region $a_p$ and the detected region $a_s^i$ using the vision-language model GME-Qwen2VL~\cite{qwen2vl}, yielding representations $E_p$ and $E_s^i$. Their cosine similarity is weighted by the frame-level confidence:
\begin{equation}
s_i = \tilde{c}_i \cdot \mathrm{sim}_{\cos}(E_p, E_s^i).
\end{equation}

We define two complementary statistics: the mean similarity
\begin{equation}
Q = \frac{1}{N}\sum_{i=1}^{N} s_i,
\end{equation}
which captures per-frame identity fidelity, and the temporal coverage ratio
\begin{equation}
P = \frac{1}{N}\sum_{i=1}^{N} \mathds{1}[s_i > 0],
\end{equation}
which measures the persistence of valid product presence across time.

The final ICScore combines these two components through a coverage-aware multiplicative weighting:
\begin{equation}
\mathrm{ICScore} = Q \cdot \big(0.6 + 0.4 \cdot P^{0.6}\big).
\end{equation}
This formulation enforces the joint requirement of appearance fidelity and temporal persistence: a video achieves a high score only when the product remains both visually consistent and consistently present throughout the sequence.

\textbf{VTScore.}
Visual Text Score (VTScore) evaluates the accuracy and temporal stability of visual text in EVF videos. It captures two complementary aspects: (i) fidelity to the reference slogan or packaging text and (ii) temporal consistency of the rendered text across frames.

We first detect textual regions using an OCR engine~\cite{ppocr} and associate text instances across frames. For frame $i$, let $t_i$ denote the recognized text and $c_t^i \in [0,1]$ the corresponding confidence score. Text similarity between frames $i$ and $j$ is defined as
\begin{equation}
\mathrm{sim}_{\text{text}}(i,j) = 1 - \mathrm{CER}(t_i, t_j),
\end{equation}
where $\mathrm{CER}$ denotes the character error rate; higher similarity indicates greater textual consistency.

\textit{Reference fidelity.}
To quantify how faithfully the generated video preserves the intended text, we compare each frame with the reference text $t_0$. The reference fidelity score is defined as
\begin{equation}
S_{\mathrm{ref}} =
\frac{1}{N}
\sum_{i=1}^{N}
\Big(
\mathrm{sim}_{\text{text}}(t_0, t_i)
\cdot
c_t^i
\Big),
\end{equation}
which jointly accounts for textual correctness and recognition confidence. This formulation penalizes both incorrect substitutions and cases where text becomes unreadable or disappears.

\textit{Temporal stability.}
To measure frame-to-frame consistency, we compute similarity between consecutive frames. Let $\bar{c}_t^i = \tfrac{1}{2}(c_t^i + c_t^{i+1})$ denote the average confidence of adjacent frames. The temporal stability score is defined as
\begin{equation}
S_{\mathrm{temporal}} =
\frac{
\sum_i \mathrm{sim}_{\text{text}}(t_i, t_{i+1}) \cdot \bar{c}_t^i
}{
\sum_i \bar{c}_t^i + \varepsilon
},
\end{equation}
where $\varepsilon$ is a small constant for numerical stability.

The final VTScore combines the two components:
\begin{equation}
\mathrm{VTScore} =
\frac{1}{2}
\left(
S_{\mathrm{ref}} + S_{\mathrm{temporal}}
\right).
\end{equation}
This unified formulation integrates textual correctness, readability, and temporal persistence, ensuring that high scores are achieved only when text remains accurate and stable throughout the video.

\textbf{CCScore.}
The Creativity Coherence Score (CCScore) evaluates the creative quality of EVF videos from a structured visual narrative perspective. Rather than treating creativity as a static aesthetic attribute, CCScore assesses how visual presentation and motion evolve over time while remaining coherent and aligned with the intended commercial message.

Given a video, we uniformly sample $N$ frames and provide the sequence to a multi-modal large language model (MLLM)~\cite{qwen2vl,internvl3}. The MLLM is prompted to perform structured reasoning over the temporal progression of the sampled frames and to produce three complementary sub-scores. Because MLLM judges remain unreliable on fine-grained spatial and relational reasoning~\cite{lu2026domllmsspace}, we do not treat these sub-scores as ground truth and instead check CCScore against human rankings (Sec.~\ref{sec:human_alignment}).

\textit{Visual narrative flow.}
This component measures whether the video exhibits coherent temporal progression instead of fragmented or disconnected visual segments. The MLLM analyzes product visibility, background dynamics, camera motion, and transitions across segments, and assigns a normalized score $F_{\text{flow}} \in [0,1]$ reflecting the smoothness and continuity of narrative development.

\textit{Creative evolution.}
This component captures the presence and progression of purposeful creative elements over time. The MLLM examines changes in camera behavior, composition, stylistic effects, and animated text or graphics, and assigns a score $F_{\text{evo}} \in [0,1]$ indicating the extent to which creative variations are introduced and meaningfully developed throughout the sequence.

\textit{Semantic coherence.}
To ensure that creativity remains aligned with commercial intent, this component evaluates whether the visual evolution reinforces or supports the underlying product theme. The MLLM outputs a coherence score $F_{\text{sem}} \in [0,1]$ reflecting the consistency between creative presentation and the intended message.

The final CCScore is computed as the average of the three components:
\begin{equation}
\mathrm{CCScore} = \frac{1}{3} ( F_{\text{flow}} + F_{\text{evo}} + F_{\text{sem}} ).
\end{equation}
The MLLM returns the sub-scores on a 1--10 scale, which we map to $[0,1]$ via $F = (s-1)/9$ before averaging.
By jointly modeling narrative continuity, creative progression, and semantic alignment within a unified evaluation, CCScore provides a structured and interpretable measure of creative quality in EVF videos.

\subsection{Framework}

\textbf{Stage I: Supervised Fine-Tuning.}
In the first stage, we perform SFT on a curated dataset of e-commerce image–text–video triples.
The dataset contains structured prompts and product-centered video clips that reflect real EVF composition patterns.
Given a conditioning pair $(x_{\text{ref}}, p)$ consisting of a reference product image and textual description, the model is trained with the FM objective to reconstruct the target video.
This stage establishes domain-specific priors, enabling the model to learn fundamental EVF characteristics such as product preservation, visual text layout, and common motion patterns.
The resulting model serves as a domain-adapted initialization for subsequent alignment.

\textbf{Stage II: RL via GRPO.}
Although SFT provides basic generation capability, it does not explicitly optimize the structured commercial objectives required in real e-commerce scenarios.
We therefore introduce a reinforcement learning stage based on GRPO~\cite{shao2024deepseekmath} to directly optimize the proposed reward components.

For each conditioning input, the model samples a group of $G$ candidate videos $\{v_i\}_{i=1}^{G}$.
Each video receives a scalar reward defined as
\begin{equation}
R(v_i) = \frac{1}{3}
\left(
\mathrm{ICScore}(v_i) +
\mathrm{VTScore}(v_i) +
\mathrm{CCScore}(v_i)
\right).
\end{equation}
The group-wise advantage is computed by normalizing rewards within the sample group, and the policy is updated by maximizing the clipped GRPO objective.
This procedure encourages the model to increase structured EVF rewards while maintaining stable training dynamics and generation diversity.

\textbf{Discussion.}
The two stages play complementary roles: SFT provides a domain-aligned visual foundation, whereas the GRPO stage explicitly optimizes structured commercial constraints through reward-driven learning.
Together, they form a hierarchical training pipeline that improves product fidelity, textual stability, and creative coherence in EVF video generation.

\section{Experiments}\label{sec:exp}

\subsection{Experiment setting}\label{subsec:setting}
\textbf{Supervised Fine-Tuning (SFT).}
In the first stage, we perform domain adaptation on Wan2.2-I2V-A14B using our curated EVF dataset, EVF-32K~\cite{ling2026evfbench}, which contains approximately 32K image--text--video triplets.
The dataset spans 44 e-commerce product categories and is filtered through multiple quality-control steps, including image screening, video quality verification, and textual consistency checking.
For evaluation, we use a held-out benchmark drawn from the same domain distribution, with identical input constraints and protocols for all compared models.

Following the Wan I2V architecture, we update only the \textit{high-noise expert} while keeping the \textit{low-noise expert} frozen.
This design preserves the general generation capability of the pretrained model while allowing the high-noise pathway to adapt to EVF-specific structures.

Training is performed on 16$\times$NVIDIA B200 GPUs with mixed-precision training and gradient checkpointing enabled to reduce memory usage.
Videos are trained at a spatial resolution of $960 \times 960$ with 81 frames.
The SFT stage runs for 72 hours and produces a domain-adapted model (Wan2.2-SFT) that captures EVF-specific visual structures such as product-centered composition, Chinese text layout, and common commercial motion patterns.

\textbf{Reinforcement Learning via GRPO.}
The second stage applies Group Relative Policy Optimization (GRPO) to further align the model with EVF reward signals.
During the RL stage, we follow the same expert-update strategy as in SFT: only the \textit{high-noise expert} is updated, while the \textit{low-noise expert} remains frozen to maintain generation stability.

GRPO requires sampling multiple trajectories for each prompt.
To control GPU memory consumption, we adopt a serial multi-round sampling strategy, which enables flexible adjustment of the group size without increasing peak memory usage.
For all experiments, we use a batch size of 8 per policy update.

To improve computational efficiency, video generation during RL sampling is performed at a reduced spatial-temporal resolution of $480 \times 480$ with 49 frames.
This configuration substantially lowers memory and sampling cost while preserving the structural characteristics required for reward computation.

Due to the stochastic nature of GRPO sampling and reward evaluation, each training iteration is computationally intensive.
In our setup, a single optimization step takes approximately 2.3 hours, including group video sampling, reward evaluation with ICScore, VTScore, and CCScore, and policy updates.
This stage produces the final EVFGen model.

\subsection{Evaluation Setups}\label{subsec:eva_setup}

\textbf{Baselines.}
We compare EVFGen with both commercial and open-source video generation systems. Closed-source baselines include Taobao Xingchen~\cite{taobao2025xingchen}, Hailuo 02~\cite{minimax2025hailuo}, Seedance 1.0 mini~\cite{jimeng}, and Kling 2.1 Std~\cite{keling}; open-source baselines include LTX-Video-13B~\cite{ltxvideo}, HunyuanVideo~\cite{hunyuanvideo}, StepVideo~\cite{stepvideo}, and Wan2.2-I2V-A14B~\cite{wan21}. We also fine-tune Wan2.2-I2V-A14B on our EVF dataset as Wan2.2-SFT to separate the effect of domain adaptation from reward-driven optimization.

For closed-source models we query the official APIs, and for open-source baselines we use the official implementations and released weights. Inputs are kept identical---the same prompt and the same reference image---whenever the model interface supports them, and all locally run models follow a unified protocol on 16$\times$NVIDIA B200 GPUs.

Wan2.2-SFT and EVFGen share the backbone and the training configuration reported in Sec.~\ref{subsec:setting}; they differ only in the SFT and RL stages, so the gap between them isolates the effect of reward-driven optimization. Evaluations are conducted at the original resolution and averaged over multiple random seeds.

\begin{figure}[!t]
\centering
\includegraphics[width=\columnwidth]{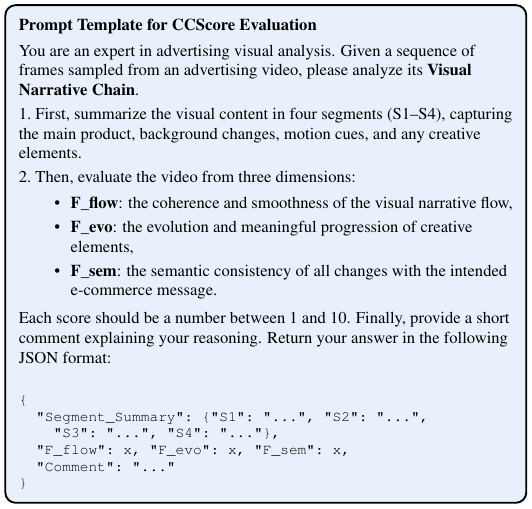}
\caption{Prompt template used to compute CCScore: the MLLM summarizes the video into four segments and returns 1--10 sub-scores for narrative flow, creative evolution, and semantic coherence in JSON.}
\label{fig:ccscore_prompt}
\end{figure}

For completeness, we provide the exact prompt used for evaluating the CCScore.
CCScore is computed by instructing a multi-modal large language model (Qwen3VL-8B~\cite{qwen2vl}) to analyze the temporal evolution of the video and produce three structured sub-scores: \textit{visual narrative flow}, \textit{creative evolution}, and \textit{semantic coherence}. The full prompt template is shown in Fig.~\ref{fig:ccscore_prompt}.

\begin{figure*}[!tp]
\centering
\includegraphics[width=.95\linewidth]{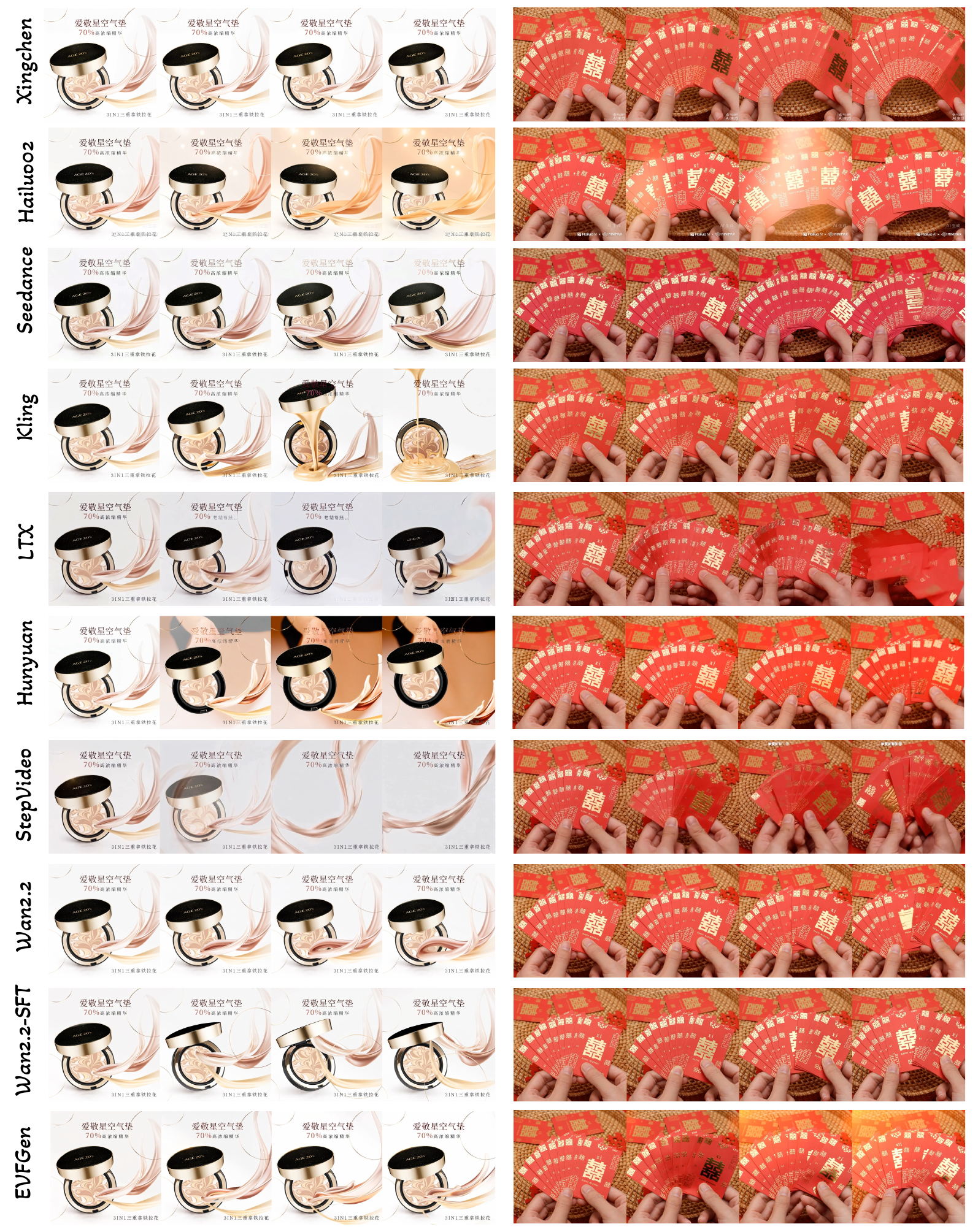}
\caption{
Qualitative comparison on two product categories, covering the eight closed- and open-source baselines together with the domain-adapted Wan2.2-SFT and EVFGen.
}
\label{fig:qualitative_supply}
\end{figure*}

This prompt structure ensures consistent reasoning across samples and enables the MLLM to provide interpretable, segment-based evaluations that correspond to the three sub-components of CCScore.

\subsection{Evaluation Metrics}

\textbf{AesScore}~\cite{schuhmann2024christophschuhmann}.
AesScore measures the perceptual aesthetic quality of generated frames. Following OpenS2V~\cite{opens2v}, each frame is encoded using CLIP to obtain a high-level semantic–visual representation, which is then fed into a lightweight MLP head trained for aesthetic prediction. This hybrid design leverages CLIP’s strong semantic priors while allowing the MLP to specialize toward aesthetic cues such as composition, lighting, harmony, and photographic style. Averaging the per-frame predictions yields a robust estimate of overall visual appeal, making AesScore a reliable proxy for human aesthetic preference.

\textbf{GmeScore}~\cite{opens2v}.
GmeScore evaluates text–video semantic relevance. Prior metrics typically rely on CLIP~\cite{clip} or BLIP-based scoring~\cite{BLIPScore}, but these models suffer from two limitations: (i) feature space inconsistency between text and video embeddings, and (ii) restricted text encoders (e.g., CLIP’s 77-token limit), which prevents them from handling the long and structurally rich prompts used in modern diffusion–transformer video models. To address these issues, OpenS2V adopts GME~\cite{opens2v}, a multimodal embedding model fine-tuned on Qwen2-VL~\cite{qwen2vl}. GME provides unified, variable-length text encoding and stronger visual grounding, enabling GmeScore to produce stable and more accurate text–video relevance assessments across diverse prompt styles.

\textbf{Motion}~\cite{Vbench,opens2v,tcsvt_mogenvd}. To evaluate dynamic quality, Motion quantifies both the magnitude and smoothness of motion across consecutive frames. We compute optical flow between adjacent frames using a lightweight flow estimator and measure the flow amplitude and temporal variance to characterize how vivid and natural the motion is.
Higher Motion indicates that the video exhibits meaningful, non-static motion patterns. This is particularly relevant because pretrained video models often produce overly static outputs. Enhancing Motion is also aligned with EVF requirements, although excessive or chaotic motion is penalized in CCScore.

\input{tables/quantitative}

\subsection{Qualitative Results}\label{subsec:qual}

Fig.~\ref{fig:qualitative_supply} compares EVFGen with eight representative closed- and open-source baselines on both product categories. Kling 2.1 Std produces dynamic motions and engaging transitions but often suffers from unstable or distorted Chinese text. Wan2.2-I2V-A14B preserves text and product identity better, yet its outputs are relatively static and occasionally contain local text artifacts. Wan2.2-SFT improves motion diversity through domain adaptation, but still shows product inconsistency, especially for reflective materials and fine-grained textures.

In contrast, EVFGen maintains stable product geometry, material details, and readable text while generating more coherent and diverse motion. These results show that reward-driven optimization enhances creative expressiveness without sacrificing the structural and textual reliability required for EVF generation.

\subsection{Quantitative Results}

Table~\ref{tab:quantitative} reports results on six metrics. Among closed-source models, Kling 2.1 Std performs best overall, achieving the highest Motion score among commercial systems (55.81\%) and strong VTScore (79.34\%) and CCScore (63.27\%), although its ICScore (50.06\%) still trails EVFGen (52.91\%), indicating limited product identity preservation. Among open-source models, Wan2.2-I2V-A14B attains the best AesScore, ICScore, VTScore, and CCScore, while LTX-Video-13B scores higher on GmeScore and Motion; as a group, however, open-source baselines show weaker motion diversity and product fidelity than commercial systems.

The four commercial systems occupy narrow bands on the three EVF metrics, and none of the four open-source systems reaches even the lowest commercial value on any of them (VTScore 69.12\% versus 75.20\%, CCScore 55.17\% versus 57.41\%, ICScore 40.53\% versus 45.07\%); LTX-Video-13B and StepVideo additionally record the two weakest aesthetic scores of all ten configurations (20.20\% and 20.68\%).

Domain adaptation improves the shared backbone: Wan2.2-SFT notably increases Motion from 48.34\% to 54.05\% and ICScore from 40.53\% to 49.20\%. EVFGen further achieves the best ICScore (52.91\%), VTScore (85.69\%), and CCScore (69.23\%), and it also ranks first on GmeScore (59.43\%) and Motion (56.20\%) and second on AesScore (31.65\%). It therefore leads five of the six metrics, showing that reward-driven optimization jointly improves product fidelity, text stability, and creative coherence without degrading general video quality.

Two cross-checks tie Table~\ref{tab:quantitative} to the rest of the evaluation. Among the three EVF metrics, the gap between the two groups is widest on VTScore and ICScore (6.08 and 4.54 points) and narrowest on CCScore (2.24 points), so identity and text stability separate them more than semantic alignment, on which the open-source systems stay competitive. The ranking induced by the reward components also matches human judgment: EVFGen attains the highest human win rate in Fig.~\ref{fig:human_alignment}, the metric-level counterpart of its leading ICScore, VTScore, and CCScore in Sec.~\ref{sec:human_alignment}.

\subsection{Ablation Study}
\label{subsec:ablation}

\begin{figure*}[!t]
\centering
\includegraphics[width=\textwidth]{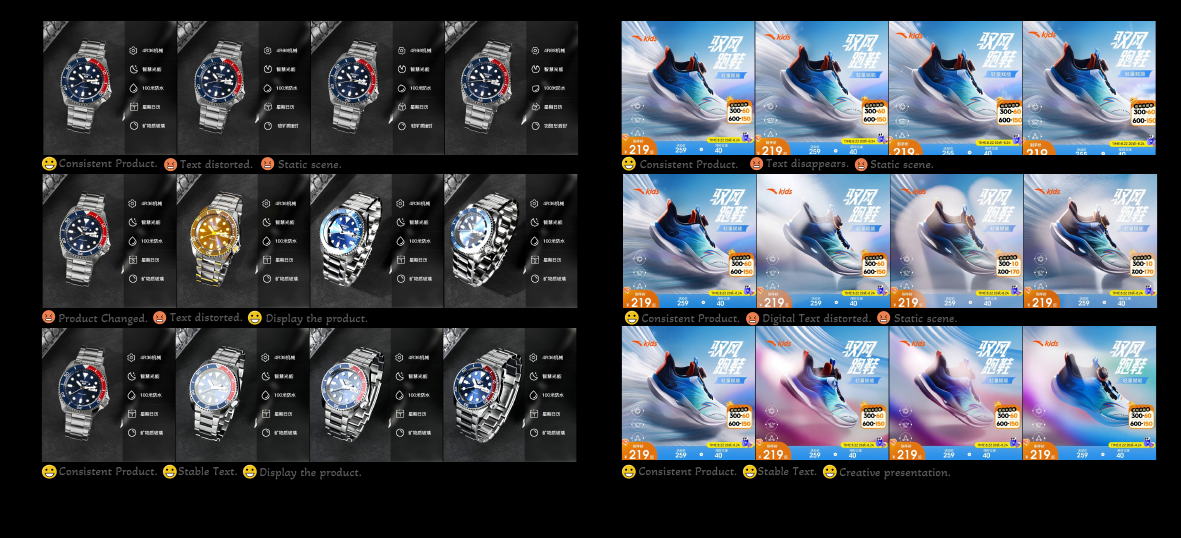}
\caption{
Qualitative ablation along the training pipeline.
Rows: the Wan2.2-I2V-A14B backbone, the domain-adapted variant (+SFT), and the full EVFGen; the two panels show two product categories, four samples each.
Smiling and frowning faces mark criteria that are satisfied or violated.
}
\label{fig:qualitative}
\end{figure*}

We ablate two factors: the GRPO group size $G$, reported quantitatively in Table~\ref{tab:ablation}, and the training pipeline, illustrated qualitatively in Fig.~\ref{fig:qualitative}.

\textbf{Group size.}
The group size $G$ controls how many trajectories are jointly compared when computing relative advantages.
As shown in Table~\ref{tab:ablation}, increasing $G$ consistently improves performance across all three EVF-specific metrics.

With $G=2$, reward normalization exhibits higher variance, which corresponds to less stable optimization and weaker alignment, particularly on ICScore and CCScore.
Increasing to $G=4$ improves stability and yields noticeable gains in all three metrics (ICScore: 46.22\% $\rightarrow$ 49.37\%, VTScore: 76.15\% $\rightarrow$ 82.10\%, CCScore: 60.33\% $\rightarrow$ 64.97\%).
Further increasing to $G=8$ enhances the model’s ability to distinguish fine-grained reward differences, achieving the highest scores across ICScore (52.91\%), VTScore (85.69\%), and CCScore (69.23\%); this is the configuration reported as EVFGen in Table~\ref{tab:quantitative}.

These results suggest that sufficient intra-group comparison is beneficial for GRPO-based optimization, as a larger $G$ provides more stable relative advantage estimates and thus smoother training dynamics under multi-objective EVF rewards.
The step from $G=4$ to $G=8$ doubles the number of sampled trajectories per prompt; we adopt $G=8$ as a balance between alignment quality and sampling cost.

\textbf{Training pipeline.}
Fig.~\ref{fig:qualitative} shows the qualitative effect of each training stage on two product categories.
Wan2.2-I2V-A14B (\emph{Base}) preserves text and product identity but produces fairly static outputs with local text artifacts.
Domain-adaptive SFT (\emph{+SFT}) improves motion diversity through domain adaptation and raises all six metrics, yet on reflective materials and fine-grained textures the package can still shift its proportions and label layout.
The full EVFGen keeps the improved motion and further strengthens product consistency and text stability, showing that the reward-driven stage, rather than domain adaptation alone, is responsible for the larger part of the gain.

\input{tables/ablation}

\subsection{Human Preference Alignment} \label{sec:human_alignment}
To evaluate whether EVFGen aligns with real human preferences, we conduct a controlled human study involving \textbf{50 annotators}. Each annotator evaluates \textbf{16 samples}, where each sample consists of \textbf{three videos} generated from the same input condition by the following models: Wan2.2 (pretrained), Wan2.2-SFT (domain-adapted), EVFGen (ours).

\begin{figure}[!t]
\centering
\includegraphics[width=0.84\columnwidth]{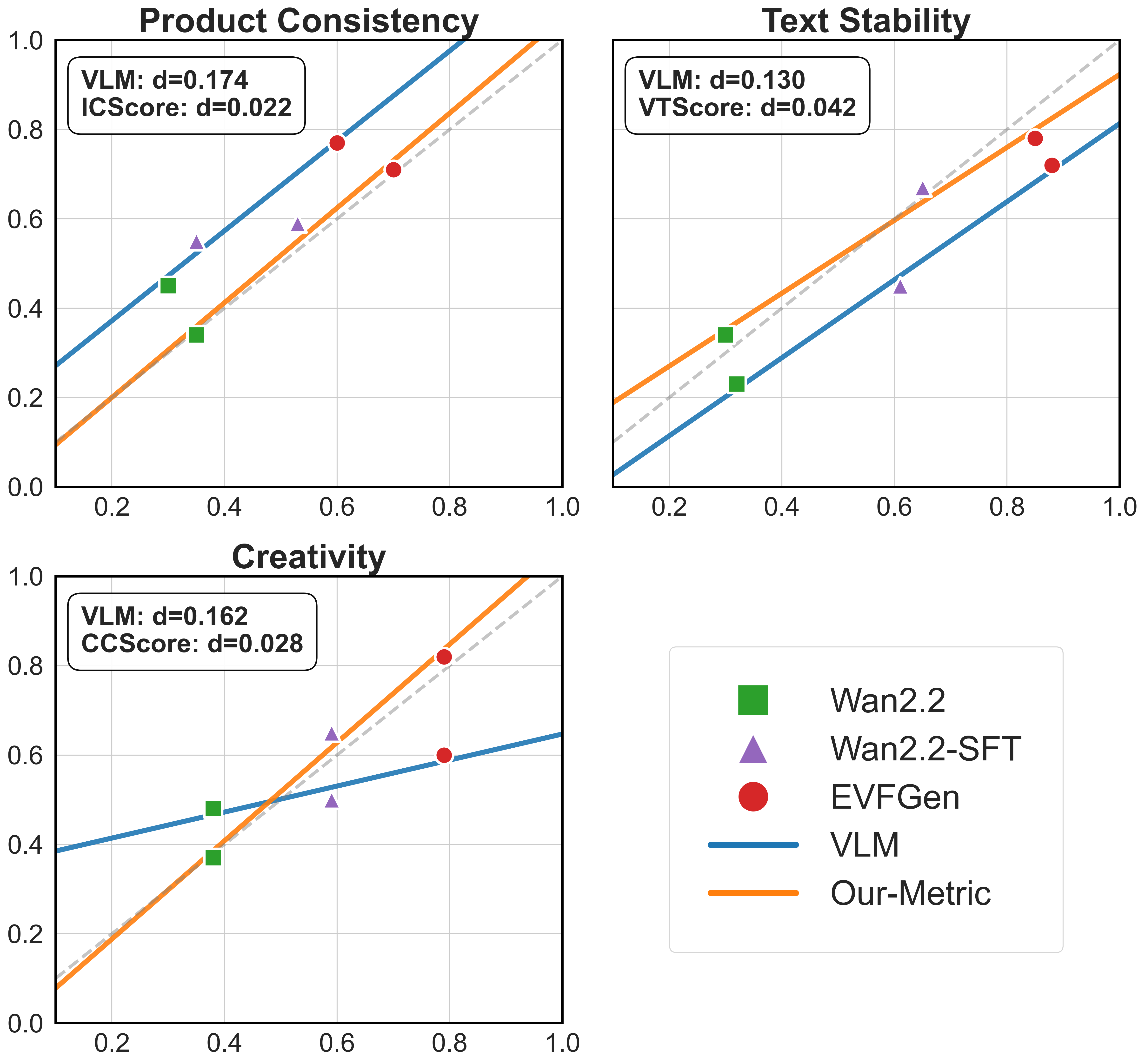}
\caption{Human--metric alignment on EVF-Rewards. Plots compare human win-rates (x-axis) with metric predictions (y-axis).}
\label{fig:human_alignment}
\end{figure}

For each triplet, annotators are asked to \textbf{rank the three videos from best to worst} according to one EVF dimension: product consistency, Chinese text stability, or creative coherence. Ties are permitted: videos judged equivalent receive the same rank, and the corresponding win is shared equally among the tied models.

To compare human judgments with automatic evaluation, each video is additionally scored using:
\begin{itemize}
    \item the proposed EVF metrics (ICScore, VTScore, CCScore), and
    \item a baseline vision-language model (VLM) evaluator prompted to assess the same dimensions.
\end{itemize}

The VLM outputs are normalized to enable ranking-based comparison.
For each evaluation modality---\textbf{Human}, \textbf{VLM}, and \textbf{Metric}---the \textbf{WinRate} of a model is the average, over the 16 samples, of the fraction of wins it obtains in that sample, with ties counted as described above.

This setup enables a three-way comparison between human judgments, general-purpose VLM evaluation, and the proposed EVF reward metrics. As shown in Fig.~\ref{fig:human_alignment}, ICScore, VTScore, and CCScore track human win rates more closely than the VLM evaluator, and EVFGen attains the highest human win rate among the three compared models. Since win rates are aggregated over 16 samples, one sample corresponds to 6.25 percentage points; we therefore interpret these results as descriptive evidence of alignment rather than as a statistical test.

\section{Conclusion}

We presented EVFGen, a reinforcement learning framework for structured e-commerce visual effects generation. By decomposing commercial video quality into three human-aligned reward components, EVFGen directly optimizes product fidelity, textual stability, and creative coherence within a unified GRPO-based training pipeline.
Extensive quantitative evaluations, qualitative comparisons, and human preference studies demonstrate consistent improvements over both open-source and closed-source baselines.
These results highlight the potential of structured reward-driven optimization for aligning diffusion-based video models with real-world commercial constraints, offering a practical direction for high-quality e-commerce content generation.

\bibliographystyle{IEEEtran}
\bibliography{references}


\end{document}

%% file: tables/quantitative.tex
\begin{table*}[!t]
\centering
\footnotesize
\caption{Quantitative comparison on our benchmark (best \textbf{bolded}, second-best \underline{underlined}).}
\label{tab:quantitative}
\resizebox{0.95\textwidth}{!}{
    \begin{tabular}{l|c c c|c c c}
    \toprule
    \textbf{Model} &
    \textbf{AesScore$\uparrow$} &
    \textbf{GmeScore$\uparrow$} &
    \textbf{Motion$\uparrow$} &
    \textbf{ICScore$\uparrow$} &
    \textbf{VTScore$\uparrow$} &
    \textbf{CCScore$\uparrow$} \\
    \midrule
    \multicolumn{7}{c}{\textit{Closed-Source Models}} \\
    \midrule
    Taobao Xingchen~\cite{taobao2025xingchen}    & 26.90\%  & \underline{59.03\%}  & 54.33\%   & 46.27\% & 78.65\% & 57.41\% \\
    Hailuo 02~\cite{minimax2025hailuo}           & 27.11\%  & 58.32\%    & 55.13\%  & 47.11\%   & 75.20\%   & 60.10\% \\
    Seedance 1.0 mini~\cite{jimeng}      & 27.52\%  & 57.17\%   & 53.02\%   & 45.07\%   & 76.13\%   & 59.07\% \\
    Kling 2.1 Std~\cite{keling}          & \textbf{31.76\%} & 58.14\% & \underline{55.81\%} & \underline{50.06\%} & \underline{79.34\%} & \underline{63.27\%} \\
    \midrule
    \multicolumn{7}{c}{\textit{Open-Source Models}} \\
    \midrule
    LTX-Video-13B~\cite{ltxvideo}                & 20.20\% & 56.83\% & 49.11\% & 32.91\% & 62.33\% & 51.73\% \\
    HunyuanVideo~\cite{hunyuanvideo}             & 28.16\% & 54.50\% & 48.01\% & 38.88\% & 65.09\% & 50.09\% \\
    StepVideo~\cite{stepvideo}                   & 20.68\% & 53.22\% & 48.31\% & 30.65\% & 61.95\% & 49.00\% \\
    Wan2.2-I2V-A14B~\cite{wan21}           & 29.05\% & 56.78\% & 48.34\% & 40.53\% & 69.12\% & 55.17\% \\
    \midrule
    \multicolumn{7}{c}{\textit{Finetuned \& RL Models}} \\
    \midrule
    Wan2.2-SFT  & 31.47\% & 58.90\% & 54.05\% & 49.20\% & 76.43\% & 62.18\% \\
    EVFGen    & \underline{31.65\%} & \textbf{59.43\%} & \textbf{56.20\%} & \textbf{52.91\%} & \textbf{85.69\%} & \textbf{69.23\%} \\
    \bottomrule
    \end{tabular}
}
\end{table*}

%% file: tables/ablation.tex
\begin{table}[!t]
\centering
\caption{ Ablation study on group size $G$.}
\label{tab:ablation}
\normalsize
\begin{tabular}{c|c c c}
\toprule
\textbf{GroupNum} & \textbf{ICScore$\uparrow$} & \textbf{VTScore$\uparrow$} & \textbf{CCScore$\uparrow$} \\
\midrule
2 & 46.22\% & 76.15\% & 60.33\% \\
4 & 49.37\% & 82.10\% & 64.97\% \\
8 & 52.91\% & 85.69\% & 69.23\% \\
\bottomrule
\end{tabular}
\end{table}